\documentclass[10pt,twocolumn]{article}

\usepackage[T1]{fontenc}
\usepackage{lmodern}
\usepackage[margin=0.75in,columnsep=0.25in]{geometry}
\usepackage{cite}
\usepackage{amsmath,amssymb,amsfonts}
\usepackage{algorithm}
\usepackage{algpseudocode}
\usepackage{graphicx}
\usepackage{booktabs}
\usepackage{multirow}
\usepackage{xcolor}
\usepackage{url}
\makeatletter
\g@addto@macro\UrlBreaks{\do-\do_}
\makeatother
\usepackage{microtype}
\usepackage[hidelinks,hyperfootnotes=false]{hyperref}

\makeatletter
\long\def\@makecaption#1#2{%
  \vskip\abovecaptionskip
  \sbox\@tempboxa{\small\textbf{#1:} #2}%
  \ifdim \wd\@tempboxa >\hsize
    {\small\textbf{#1:} #2\par}
  \else
    \global \@minipagefalse
    \hb@xt@\hsize{\hfil\box\@tempboxa\hfil}%
  \fi
  \vskip\belowcaptionskip}
\makeatother

\newcommand{\vecb}[1]{\mathbf{#1}}
\newcommand{\matb}[1]{\mathbf{#1}}
\DeclareMathOperator{\tr}{tr}
\DeclareMathOperator{\clip}{clip}

\begin{document}

\twocolumn[
\begin{@twocolumnfalse}
\begin{center}
{\Large\bfseries Motion-Dependent Uncertainty for Asynchronous Stereo\\[0.25em]
Human Pose Reconstruction: A Controlled Reliability Study\par}
\vspace{1.2em}
\begin{tabular*}{\textwidth}{@{\extracolsep{\fill}}ccc@{}}
Jigyashman Hazarika & Prince Kumar & Dr.\ Karthik Vasu\textsuperscript{*} \\
\texttt{24ug1byai019@bmsit.in} & \texttt{24ug1byai065@bmsit.in} & \texttt{v.karthik@bmsit.in} \\
Dept.\ of AIML, BMSIT\&M & Dept.\ of AIML, BMSIT\&M & Dept.\ of AIML, BMSIT\&M \\
Bengaluru, India & Bengaluru, India & Bengaluru, India
\end{tabular*}
\vspace{1.3em}
\end{center}
\end{@twocolumnfalse}
]
\begingroup
\renewcommand\thefootnote{*}%
\footnotetext{\raggedright Corresponding author: Dr.\ Karthik Vasu\\(\texttt{v.karthik@bmsit.in}).}%
\endgroup

\noindent{\large\bfseries Abstract}\par
\vspace{0.55em}
\noindent Conventional multi-view triangulation assumes that cross-camera image detections correspond to the same physical instant. In consumer asynchronous stereo systems operating under unequal frame rates, residual clock offsets, fast athletic motion, and multi-person crossings, this assumption fails and leaves residual timing errors whose severity depends strongly on joint motion. We present \textbf{AST-Cov}, an analytical, training-free reliability framework that propagates first-order image-plane velocity uncertainty ($\sigma_{\Delta t,i}^2 \vecb{g}_i\vecb{g}_i^\top$), together with spatial detector and calibration covariances, through Huber-whitened triangulation, and adds observability-aware abstention and association-gated temporal interpolation ($\le 85\,\mathrm{ms}$ gap). To separate uncertainty ranking from changes in reconstruction accuracy, we introduce a matched-coordinate protocol (\texttt{A0}) that shares bit-identical 3D coordinates ($\le 0.0\,\mathrm{mm}$ difference) with spatial isotropic baselines (\texttt{B7}). Across 152 reserved synthetic trajectories spanning 19 regimes and $N=8$ independent seed clusters, \texttt{A0} reduces Area Under the Risk-Coverage Curve (AURC) relative to \texttt{B7} by 16.84\% ($-6.394\,\mathrm{mm}$, 95\% CI $[-10.050, -2.963]\,\mathrm{mm}$) on primary asynchronous regimes, 13.82\% across all asynchronous regimes, and 7.22\% on unseen chirp motion. All eight clusters favor \texttt{A0} (unadjusted one-sided exact permutation $p=0.00391$), but conservative 18-test Holm--Bonferroni correction gives $p_{\mathrm{Holm}}=0.07031$, so multiplicity-corrected significance at $\alpha=0.05$ is not claimed. Rank-one directionality adds 3.90\% on primary curved/drifting regimes but falls to 0.73\% ($p=0.17188$) on unseen chirp motion, and covariance-weighted optimization gives no meaningful full-coverage accuracy benefit ($0.45\%$). Nominal 95\% covariance ellipsoids are empirically uncalibrated (53.06\%--100.00\% coverage). On four reserved local collegiate tennis stereo intervals evaluated with anatomical consistency proxies (without real-world 3D ground truth), association gating eliminates bridged identity switches and reduces multi-person bone-length coefficient of variation from 37.03\% (and 107.64\% without gating) to 7.81\% at 46.85\% coverage, with 1.27--1.86\,ms/frame CPU reconstruction overhead and $\sim$35\,ms centered lookahead.

\vspace{0.6em}

\section{Introduction}

This work started while we were building an ungenlocked dual-camera markerless pipeline for monitoring sports kinematics. Consumer cameras without hardware synchronization run at unequal frame rates (e.g., 30\,Hz versus 60\,Hz) and drift apart, and players occlude and cross one another. Downstream gait and stroke analyses then show abrupt 3D spikes. Spatial detector failures cause some of them, but most arise because triangulation treats velocity-lagged or identity-switched observations as clean, simultaneous measurements. Multi-camera studio domes are expensive and 3D ground-truth labels for neural lifters are scarce, so we asked a narrower question: can analytical first-order propagation of timing uncertainty, combined with geometric and track-continuity abstention, flag or isolate degraded 3D joint estimates before they corrupt downstream kinematics?

Reconstructing three-dimensional human kinematics from widely separated two-view cameras is a central problem in markerless motion capture, human--computer interaction, robotics, and applied sports biomechanics. Standard geometric triangulation methods treat 2D joint detections across cameras as simultaneous projections of a static 3D point \cite{hartley1997triangulation,hartley2004multiple}. In low-cost deployments such as consumer dual-camera rigs without hardware genlock, this assumption routinely breaks down because of unequal nominal frame rates (e.g., 30\,Hz versus 60\,Hz), uncompensated clock offsets, clock drift, variable-frame-rate jitter, partial occlusions, narrow baseline geometry, and ambiguous multi-person identity switches.

When a temporal mismatch $\delta t$ persists after nearest-frame pairing or approximate software synchronization, an athlete moving at velocity $\dot{\vecb{X}}(t)$ induces a structured image-plane discrepancy $\vecb{g}_i \delta t$ tangent to the apparent 2D joint trajectory $\vecb{g}_i \in \mathbb{R}^2$. Temporal alignment alone, whether by nearest-frame selection or linear keypoint interpolation, does not tell downstream consumers how reliable each resulting 3D joint estimate is. A stationary torso joint observed near a frame midpoint tolerates mild asynchrony, whereas a rapidly accelerating distal joint (e.g., a wrist during an overhead or groundstroke swing) can suffer large depth and lateral errors even when its cross-view epipolar residual looks small. Pipelines that cannot tolerate catastrophic outliers therefore need to separate \emph{full-coverage reconstruction accuracy} from \emph{selective reconstruction reliability}, the ability to rank prediction risk and abstain from degraded observations.

We develop and evaluate \textbf{AST-Cov} (\emph{Motion-Aware Anisotropic Spatiotemporal Uncertainty}), an analytical, training-free reliability framework for asynchronous two-view 3D human pose reconstruction. It needs neither a synchronized studio with 4--10+ views nor a 3D neural predictor trained on large labeled sets. AST-Cov augments per-view spatial detector and calibration covariances with a first-order velocity-coupled temporal uncertainty outer product $\sigma_{\Delta t,i}^2 \vecb{g}_i\vecb{g}_i^\top$, propagates effective observation covariances through Huber-whitened Levenberg--Marquardt triangulation, and applies explicit geometric abstention together with association-gated interpolation ($\le 85\,\mathrm{ms}$ gap).

We address four research questions, each answered on confirmatory data kept separate from development:
\begin{itemize}
\item \textbf{RQ1 (Motion-Dependent Selective Ranking):} Does propagating first-order temporal velocity covariance improve risk-coverage ordering over stationary spatial uncertainty under identical reconstructed coordinates?
\item \textbf{RQ2 (Magnitude vs.\ Directionality):} How much of any uncertainty-ranking benefit comes from scalar temporal variance scaling versus the anisotropic rank-one orientation aligned with 2D joint velocity?
\item \textbf{RQ3 (Full-Coverage Accuracy \& Calibration):} Does incorporating anisotropic covariance inside nonlinear triangulation improve full-coverage 3D accuracy beyond temporal alignment alone, and are heuristic covariance ellipsoids empirically calibrated?
\item \textbf{RQ4 (Association \& Real-World Trade-Offs):} How necessary are upstream track-continuity barriers to prevent identity-crossing blowups under multi-person asynchronous capture?
\end{itemize}

\subsection{Contributions}
We present AST-Cov as a training-free reliability framework and a controlled comparison of temporal uncertainty mechanisms; we do not claim a better tracker or a more accurate end-to-end reconstructor. The contributions below are limited to results that held up in confirmatory evaluation on $N=8$ reserved synthetic seed clusters and four local CalTennis evaluation intervals:
\begin{enumerate}
\item We combine spatial confidence, calibration floors, residual timing uncertainty, and finite-difference image velocity into closed-form 3D risk scores, paired with observability and identity-continuity abstention gates. No 3D training labels are needed.
\item A matched-coordinate protocol separates uncertainty ranking from changes in the triangulated coordinates. \texttt{A0-ASTCov(Rank)} evaluates AST-Cov uncertainty on the \emph{exact} baseline coordinates ($\le 0.0\,\mathrm{mm}$ coordinate difference), and trace-matched isotropic, direction-shuffled, and $90^\circ$-rotated variants serve as negative controls.
\item On reserved synthetic benchmarks, modeling motion-dependent temporal uncertainty reduces AURC by 16.84\% on primary asynchronous regimes (13.82\% overall; 7.22\% on unseen chirp motion). Rank-one anisotropy adds $3.90\%$ on curved/drifting motion, while isotropic temporal magnitude is enough on unseen chirp motion ($0.73\%$; $p=0.17188$). Covariance-weighted optimization gives a null result for full-coverage accuracy ($0.45\%$).
\item On four reserved collegiate tennis stereo intervals without 3D motion-capture ground truth, we measure coverage--consistency trade-offs. Association gating eliminates bridged identity switches and reduces multi-person bone-length CV from 37.03\% and 107.64\% without gating to 7.81\% at 46.85\% coverage. The 95\% covariance ellipsoids are uncalibrated (53.06\%--100.00\% coverage).
\end{enumerate}

\section{Related Work}

\begin{table*}[t]
\centering
\footnotesize
\setlength{\tabcolsep}{3.5pt}
\caption{Methodological positioning of AST-Cov relative to prior triangulation, pose reconstruction, and selective risk literature.}
\label{tab:related_work}
\begin{tabular}{p{3.0cm}p{2.4cm}p{2.9cm}p{2.4cm}p{3.4cm}}
\toprule
\textbf{Method / Reference} & \textbf{Sync Model} & \textbf{Uncertainty Repr.} & \textbf{Abstention / Assoc.} & \textbf{Distinction vs.\ AST-Cov} \\
\midrule
Hartley \& Sturm \cite{hartley1997triangulation}; H\&Z \cite{hartley2004multiple} & Strict synchronous & Spatial Fisher $\matb{J}^\top \Sigma_s^{-1} \matb{J}$ & None & Omits timing residual covariance $\sigma_{\Delta t}^2 \vecb{g}\vecb{g}^\top$ \\
Huber IRLS \cite{huber1964robust} & Frame-agnostic & Scalar robust weights & None & Spatial residual influence without motion directionality \\
Spatiotemporal BA \cite{vo2020spatiotemporal}; Furgale et al.\ \cite{furgale2013unified} & Continuous offset + motion prior & Global nonlinear trajectory opt. & Multi-view BA (4--10+ views) & Heavy multi-frame prior; AST-Cov gives lightweight per-joint selective risk \\
Learnable Triang.\ \cite{iskakov2019learnable}; MVPose \cite{dong2019fast} & Synchronous 4--8+ views & Learned scalar / affinity weights & Heatmap / pictorial structure & Requires 3D studio supervision or synchronous capture \\
MetaPose \cite{usman2022metapose}; Prob.\ Triang.\ \cite{jiang2023probabilistic} & Synchronous multi-view & Heatmap + MC camera extrinsic posterior & Multi-view consensus & Spatial/extrinsic uncertainty rather than clock-offset kinematics \\
UPose3D \cite{davoodnia2024upose3d} & Synchronous 4+ views & Learned transformer aleatoric unc. & Temporal cross-view fusion & Supervised neural fusion; \texttt{B9-IsoIRLS} is only an analytical comparator \\
SyncDiffPose \cite{li2025multiview} & Weakly synced (800k frames) & Learned diffusion denoising & Temporal diffusion prior & Requires 800k-frame 3D training set; AST-Cov is training-free \\
Selective Prediction \cite{geifman2017selective,geifman2019bias} & General regression / classif. & Confidence ranking (AURC / E-AURC) & Coverage-risk reject option & Provides risk-coverage evaluation adapted here to 3D geometry \\
\textbf{AST-Cov (Ours)} & \textbf{Async + drift ($\le 85$\,ms)} & \textbf{$\Sigma_{\mathrm{det}}+\Sigma_{\mathrm{cal}}+\sigma_{\Delta t}^2\vecb{g}\vecb{g}^\top$} & \textbf{Ray/cond/unc + track barrier} & \textbf{Training-free analytical selective risk + safety barrier} \\
\bottomrule
\end{tabular}
\end{table*}

\subsection{Classical and Robust Two-View Triangulation}
Classical two-view and multi-view triangulation methods recover 3D points via optimal polynomial reprojection minimization or Gauss--Newton iteration under isotropic Gaussian pixel noise \cite{hartley1997triangulation,hartley2004multiple}. First-order covariance propagation $(\sum_i \matb{J}_i^\top \Sigma_i^{-1} \matb{J}_i)^{-1}$ is standard in photogrammetry and geometric vision \cite{hartley2004multiple}, but textbook formulations restrict $\Sigma_i$ to spatial pixel noise and assume synchronized shutters. Robust M-estimators such as Huber weighting \cite{huber1964robust} suppress gross keypoint outliers during optimization but do not model the velocity-aligned ambiguity caused by residual timestamp misalignment.

\subsection{Multi-View Uncertainty and Learned 3D Pose Lifting}
In 3D human pose estimation, supervised volumetric and algebraic methods \cite{iskakov2019learnable}, multi-way pictorial matching frameworks such as MVPose \cite{dong2019fast}, and weakly supervised heatmap lifting approaches such as MetaPose \cite{usman2022metapose} perform well in synchronized 4- to 8-camera capture studios. Recent uncertainty-aware methods incorporate Monte Carlo camera extrinsic sampling for uncalibrated views \cite{jiang2023probabilistic} or transformer-based aleatoric weighting across synchronized sequences in UPose3D \cite{davoodnia2024upose3d}. Our analytical comparator \texttt{B9-IsoIRLS} applies the isotropic spatial-confidence IRLS weighting used in this literature; it is \emph{not} a reproduction of the trained UPose3D architecture.

\subsection{Asynchronous Calibration and Continuous-Time Reconstruction}
For asynchronous cameras, continuous-time multi-sensor calibration \cite{furgale2013unified} and Spatiotemporal Bundle Adjustment (STBA) \cite{vo2020spatiotemporal} jointly optimize camera parameters, temporal offsets, and smooth motion trajectories, typically using 4--10+ overlapping views and global motion priors. More recently, SyncDiffPose \cite{li2025multiview} trains diffusion denoisers across 800,000 weakly synchronized multi-view images with 3D ground truth. Two-view markerless capture in the field has neither dense camera overlap nor labeled 3D training data, so it needs lightweight, training-free uncertainty scores together with a rule for when to abstain.

\subsection{Selective Prediction and Risk-Coverage Evaluation}
We adopt the risk-coverage curve and the Area Under the Risk-Coverage Curve (AURC) from selective prediction \cite{geifman2017selective,geifman2019bias} and apply them to two-view 3D pose regression. Table~\ref{tab:related_work} compares AST-Cov with prior work on triangulation, multi-view pose reconstruction, asynchronous bundle adjustment, and selective prediction.

\section{Problem Formulation and Methodology}

\subsection{Problem Statement and Coordinate Geometry}
Consider a dynamic 3D skeleton with $J$ anatomical joints ($J=8$ proximal and upper-body keypoints in our schema: left/right shoulders, hips, elbows, and wrists) moving continuously along unknown trajectories $\vecb{X}_j(t) \in \mathbb{R}^3$. Two calibrated cameras $i \in \{W, E\}$ observe the scene asynchronously at discrete recording timestamps $t_W = \{t_{W,k}\}_{k=1}^{N_W}$ and $t_E = \{t_{E,m}\}_{m=1}^{N_E}$ expressed in seconds. For each calibrated camera $i$, a projective mapping $\pi_i(\vecb{X}; \mathcal{K}_i, \matb{R}_i, \vecb{t}_i, \vecb{d}_i) \in \mathbb{R}^2$ projects world coordinates $\vecb{X} \in \mathbb{R}^3$ (with positive camera-frame depth $Z_i > 10^{-3}\,\mathrm{m}$) onto image pixels using intrinsics $\mathcal{K}_i$, extrinsics $(\matb{R}_i, \vecb{t}_i)$, and active lens distortion $\vecb{d}_i$ (Brown--Conrady radial-tangential or equidistant fisheye), with local image Jacobian $\matb{J}_i(\vecb{X}) = \partial \pi_i(\vecb{X}) / \partial \vecb{X} \in \mathbb{R}^{2 \times 3}$.

At camera frame $k$ of reference camera $W$, an upstream 2D detector and pose estimator output a candidate set of $M_{W,k}$ bounding boxes, keypoint coordinates $\{\vecb{u}_{W,k,j}^{(a)}\}$, and scalar confidences $\{c_{W,k,j}^{(a)}\} \subset [0, 1]$, and analogously $M_{E,m}$ candidates in camera $E$. When camera $E$ operates at a different frame rate or exhibits an unknown clock offset $\Delta t$ (ms) and linear clock drift $\beta_{\mathrm{drift}}$ (ppm), aligning stream $E$ to query time $t_q(k) = t_{W,k}(1 + \beta_{\mathrm{drift}}\times 10^{-6}) + \Delta t/1000$ leaves an irreducible temporal residual $\delta t_{i,k}$ caused by finite inter-frame spacing, interpolation discretization, and offset estimation uncertainty $\sigma_{\mathrm{off}}$.

For each attempted $(k, j)$ pair, selective 3D reconstruction produces an estimate $\hat{\vecb{X}}_{k,j} \in \mathbb{R}^3$, a triage mask $v_{k,j} \in \{0, 1\}$, and a continuous uncertainty ranking score $U_{k,j} \in \mathbb{R}_{\ge 0}$ such that:
\begin{enumerate}
\item Invalid, geometrically degenerate, or association-ambiguous observations receive an explicit failure status and are never triangulated across track switches or long gaps.
\item Among retained observations, $U_{k,j}$ orders estimates monotonically with true Euclidean error $\|\hat{\vecb{X}}_{k,j} - \vecb{X}_{k,j}\|_2$, minimizing selective risk over retained coverage fractions $c \in (0, 1]$.
\end{enumerate}

\begin{figure*}[t]
\centering
\includegraphics[width=\textwidth]{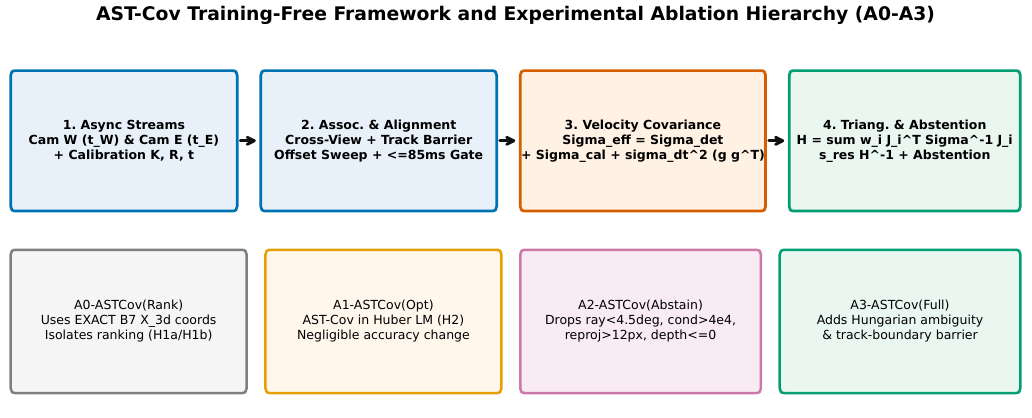}
\caption{Architectural overview of the frozen AST-Cov pipeline (\texttt{ast\_cov\_p1\_v1.0}) and the ablation hierarchy separating isolated ranking (\texttt{A0}), optimization weighting (\texttt{A1}), geometric/residual abstention (\texttt{A2}), and association-gated interpolation (\texttt{A3}).}
\label{fig:overview}
\end{figure*}

\begin{figure*}[t]
\centering
\includegraphics[width=\textwidth]{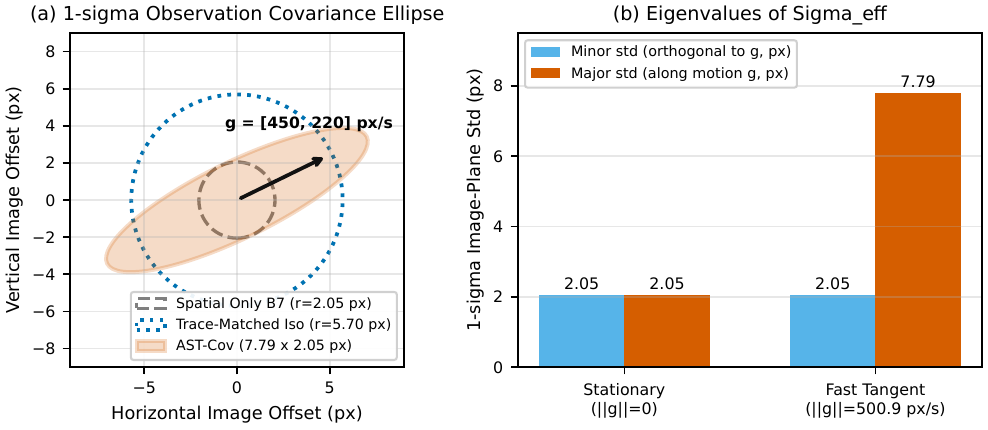}
\caption{Geometric comparison of 1-$\sigma$ observation covariance ellipses: stationary spatial-only isotropic uncertainty (\texttt{B7}, $r=2.05\,\mathrm{px}$), trace-matched isotropic control ($r=5.70\,\mathrm{px}$), and AST-Cov rank-one elongation ($7.79 \times 2.05\,\mathrm{px}$) aligned with image velocity $\vecb{g}=[450, 220]\,\mathrm{px/s}$.}
\label{fig:aniso_ellipse}
\end{figure*}

\subsection{First-Order Spatiotemporal Observation Covariance}
Let camera $i \in \{W, E\}$ observe or interpolate joint $j$ at an effective physical instant $\tilde{t}_{i,k} = t_{W,k} + \delta t_{i,k}$ around query instant $t_{W,k}$, where zero-mean timing error $\delta t_{i,k}$ has variance $\sigma_{\Delta t,i}^2$. Expanding the projected 2D position via first-order Taylor series in $\delta t_{i,k}$ yields:
\begin{multline}
\pi_i\!\left(\vecb{X}(t_{W,k} + \delta t_{i,k})\right) \approx \pi_i(\vecb{X}_k) \\
+ \underbrace{\matb{J}_i(\vecb{X}_k)\dot{\vecb{X}}(t_{W,k})}_{\vecb{g}_i \in \mathbb{R}^2}\delta t_{i,k} + \mathcal{O}\!\left(\ddot{\vecb{u}}_i\,\delta t_{i,k}^2\right),
\label{eq:taylor}
\end{multline}
where $\vecb{g}_i$ is the apparent 2D image-plane joint velocity in pixels/second ($\mathrm{px/s}$). Modeling additive spatial detection noise $\boldsymbol{\epsilon}_i^{\mathrm{det}} \sim (\vecb{0}, \Sigma_i^{\mathrm{det}})$ and calibration perturbation $\boldsymbol{\epsilon}_i^{\mathrm{cal}} \sim (\vecb{0}, \Sigma_i^{\mathrm{cal}})$ as mutually independent of timing perturbation $\delta t_{i,k}$, the effective $2\times 2$ observation covariance matrix in squared pixels ($\mathrm{px}^2$) is:
\begin{equation}
\Sigma_{\mathrm{eff},i} = \Sigma_i^{\mathrm{det}} + \Sigma_i^{\mathrm{cal}} + \sigma_{\Delta t,i}^2\,\vecb{g}_i\vecb{g}_i^\top,
\label{eq:sigma_eff}
\end{equation}
which is dimensionally consistent: $[\sigma_{\Delta t,i}^2] = \mathrm{s}^2$, $[\vecb{g}_i\vecb{g}_i^\top] = \mathrm{px}^2/\mathrm{s}^2$, so $\Sigma_{\mathrm{eff},i}$ has units of $\mathrm{px}^2$ (Fig.~\ref{fig:aniso_ellipse}).

In the frozen configuration \texttt{ast\_cov\_p1\_v1.0}, spatial terms are parameterized as isotropic image covariances $\Sigma_i^{\mathrm{det}} = \sigma_{\mathrm{det}}(c_i)^2 \matb{I}_2$ and $\Sigma_i^{\mathrm{cal}} = \sigma_{\mathrm{cal}}^2 \matb{I}_2$, with:
\begin{equation}
\sigma_{\mathrm{det}}(c_i) = 1.4 + 2.6\left(1 - \clip(c_i, 0.10, 1.0)\right)\ \mathrm{px},
\end{equation}
and $\sigma_{\mathrm{cal}} = 1.5\,\mathrm{px}$. Temporal uncertainty stds (in seconds) combine a base jitter floor $\sigma_{\mathrm{floor}} = 0.002\,\mathrm{s}$, offset estimation std $\sigma_{\mathrm{off,s}} = \sigma_{\mathrm{off,ms}}/1000$, and linear interpolation bridge residual error $\delta r_E$:
\begin{align}
\sigma_{\Delta t, W} &= \sqrt{\sigma_{\mathrm{floor}}^2 + \left(0.5\,\sigma_{\mathrm{off,s}}\right)^2}, \\
\sigma_{\Delta t, E} &= \sqrt{\sigma_{\mathrm{floor}}^2 + \left(0.35\sqrt{\Delta t_E^2 + \delta r_E^2}\right)^2 + 0.5\,\sigma_{\mathrm{off,s}}^2},
\end{align}
where $\Delta t_E$ is the median inter-frame period of camera $E$ and $\delta r_E$ is the distance from query timestamp $t_q$ to its nearest observed bracket endpoint in stream $E$. Image velocities $\vecb{g}_i$ are computed only from observed stream detections via central finite differences (falling back to one-sided differences at segment edges) within a maximum temporal gap of $0.12\,\mathrm{s}$.

To test whether the \emph{directional orientation} of the rank-one term $\vecb{g}_i\vecb{g}_i^\top$ contributes beyond temporal uncertainty magnitude alone, we evaluate a trace-matched isotropic control:
\begin{equation}
\Sigma_{\mathrm{trace},i} = \Sigma_i^{\mathrm{det}} + \Sigma_i^{\mathrm{cal}} + \frac{1}{2}\sigma_{\Delta t,i}^2 \|\vecb{g}_i\|_2^2\,\matb{I}_2,
\label{eq:trace_matched}
\end{equation}
which keeps $\tr(\Sigma_{\mathrm{trace},i}) \equiv \tr(\Sigma_{\mathrm{eff},i})$ for every joint-frame but removes directional alignment. We also evaluate direction-shuffled ($\matb{g}$ permuted across valid joints) and $90^\circ$-rotated controls, which keep the eigenvalues of $\Sigma_{\mathrm{eff},i}$.

\paragraph{Approximation Boundaries.} Equation~\eqref{eq:sigma_eff} relies on three simplifications: (i) finite-difference velocity $\vecb{g}_i$ amplifies 2D keypoint jitter at rapid stroke reversals; (ii) omitting the second-order curvature term $\frac{1}{2}\ddot{\vecb{u}}_i \delta t^2$ limits directional accuracy when motion oscillates rapidly relative to $\Delta t_E$; and (iii) independent per-view block structure neglects cross-camera correlated occlusion errors and shared clock-offset perturbations.

\subsection{Complete Frozen Pipeline (\texttt{A3\_ASTCov\_AssocGated})}
Figure~\ref{fig:overview} and Algorithm~\ref{alg:ast_cov} summarize the frozen pipeline, whose submodules are divided among ablation variants \texttt{A0}--\texttt{A3}.

\subsubsection{Within-View Tracking and Cross-View Association}
Single-view detections per frame are projected via inverse court-ground homography $\matb{H}_{p2g}$ from bounding-box bottom centers onto court coordinates. Deterministic Hungarian assignment \cite{kuhn1955hungarian,jonker1987shortest} (\texttt{linear\_sum\_assignment}) matches detections across active tracklets ($\le 0.35\,\mathrm{s}$ recency) using ground displacement penalized by $-0.5\times\mathrm{IoU}$. Frames are flagged as ambiguous whenever two detections fall within $0.90\,\mathrm{m}$ on the ground plane or when second-best assignment cost margin falls below $0.25$. Cross-view association matches candidate poses between cameras $W$ and $E$ via Hungarian assignment over median symmetric epipolar distance (using undistorted fundamental matrix $\matb{F}_{ew}$) plus $4.0\cdot\min(d_{\mathrm{ground}}, 10.0\,\mathrm{m})$, capped at $18.0\,\mathrm{px}$ and flagging ambiguity when the second-best cross-view margin is $<4.0\,\mathrm{px}$.

\subsubsection{Temporal Alignment and Observability Fallbacks}
An unsupervised offset sweep scans $\Delta t \in [-120, +120]\,\mathrm{ms}$ ($10\,\mathrm{ms}$ coarse, $2\,\mathrm{ms}$ fine) over up to 36 sampled non-ambiguous frames, minimizing capped mean reprojection error ($\min(10.0, \bar{r})\,\mathrm{px}$) regularized by $0.015\times$ intrinsic rigid-limb temporal standard deviation. Fallback guards return $\Delta t = 0\,\mathrm{ms}$ with conservative $\sigma_{\mathrm{off}} = 12.0\,\mathrm{ms}$ upon \texttt{INSUFFICIENT\_FRAMES} ($N < 8$), \texttt{INSUFFICIENT\_MOTION} (median 2D speed $< 12.0\,\mathrm{px/s}$), \texttt{AMBIGUOUS\_ASSOCIATION} ($>35\%$ ambiguous frames), or \texttt{FLAT\_OBJECTIVE} (improvement over zero lag $<0.08$), while \texttt{MULTIMODAL} profiles (distant local minima within $0.03$) fall back to conservative $\sigma_{\mathrm{off}} = 12.0\,\mathrm{ms}$.

\subsubsection{Association-Gated Interpolation}
For each query time $t_q(k)$ bracketed by $[t_{E,l}, t_{E,l+1}]$, linear interpolation is permitted \emph{only} when \texttt{safe\_interval\_mask[l]} holds: $10^{-6} < t_{E,l+1}-t_{E,l} \le 0.085\,\mathrm{s}$, identical positive track IDs ($\mathrm{tid}_{E,l} = \mathrm{tid}_{E,l+1} > 0$), and zero association ambiguity at both endpoints. Confidence propagates conservatively as $\min(c_{E,l,j}, c_{E,l+1,j})$. Because bracket interpolation looks ahead to $t_{E,l+1}$ (mean half-period + window offset sweep $\approx 35\,\mathrm{ms}$), the pipeline runs offline with bounded lookahead and is \emph{not} strictly causal.

\subsubsection{Covariance-Whitened Huber Triangulation}
Eligible pairs ($c_i \ge 0.25$, non-ambiguous) are initialized via 4-equation SVD Direct Linear Transform (DLT) on undistorted keypoints and refined over $\le 12$ damped Levenberg--Marquardt ($\lambda=10^{-3}$) iterations minimizing the covariance-whitened Huber objective ($\delta_H = 2.5$):
\begin{equation}
\min_{\vecb{X}\in\mathbb{R}^3} \sum_{i\in\{W,E\}} \rho_{\delta_H}\!\left(\left\|\Sigma_{\mathrm{eff},i}^{-1/2}\left(\pi_i(\vecb{X}) - \vecb{u}_i\right)\right\|_2\right),
\label{eq:huber_obj}
\end{equation}
with IRLS weights $w_i = \min(1, \delta_H / \max(10^{-8}, \|\matb{L}_i \vecb{r}_i\|_2))$ and positive-depth verification in both cameras.

\subsubsection{Local Fisher Covariance and \texttt{COV\_ResidualScaled}}
At convergence, the local robust Fisher information matrix $\matb{H} \in \mathbb{S}_+^3$ and regularized inverse are formed as:
\begin{equation}
\matb{H} = \sum_{i\in\{W,E\}} w_i \matb{J}_i(\hat{\vecb{X}})^\top \Sigma_{\mathrm{eff},i}^{-1} \matb{J}_i(\hat{\vecb{X}}).
\end{equation}
Because two-view 2D triangulation has $4$ scalar residual equations and $3$ 3D unknowns ($\mathrm{dof} = 4 - 3 = 1$), unclipped $\chi^2 / 1$ variance estimates fluctuate strongly. The implemented \texttt{COV\_ResidualScaled} estimator defines:
\begin{equation}
\chi^2 = \sum_{i\in\{W,E\}} w_i \|\matb{L}_i \vecb{r}_i\|_2^2, \quad s_{\mathrm{res}} = \clip\!\left(\frac{\chi^2}{2.0},\, 1.0,\, 25.0\right),
\end{equation}
yielding $\Sigma_{\mathrm{3D}} = g_{\mathrm{cal}}\, s_{\mathrm{res}}\, \matb{H}^{-1}$ (with frozen $g_{\mathrm{cal}} = 1.0$ and eigenvalue floor $\lambda_a \ge 10^{-10}\,\mathrm{m}^2$). The selective risk ranking score is $U_{\mathrm{rms}} = \sqrt{\tr(\Sigma_{\mathrm{3D}})}$. Because $s_{\mathrm{res}}$ is heuristically clipped to $[1, 25]$ and does not adapt to non-Gaussian heavy-tailed errors, $\Sigma_{\mathrm{3D}}$ is an approximate ranking score. It is neither an exact Bayesian posterior nor a calibrated 95\% confidence region.

\subsubsection{Structured Triage and Variant Isolation (\texttt{A0}--\texttt{A3})}
Each $(k, j)$ is assigned a mutually exclusive \texttt{JointStatus}: \texttt{INSUFFICIENT\_VIEWS}, \texttt{AMBIGUOUS\_ASSOCIATION}, \texttt{OPTIMIZATION\_FAILED}, \texttt{GEOMETRICALLY\_DEGENERATE} (viewing ray angle $\theta_{\mathrm{ray}} < 4.5^\circ$, condition number $\kappa_H > 4\times 10^4$, or non-positive depth), \texttt{LOW\_CONFIDENCE} (mean pixel residual $> 12.0\,\mathrm{px}$), or \texttt{VALID}.

We evaluate four incremental configurations: \texttt{A0-ASTCov(Rank)} computes AST-Cov uncertainty using the exact coordinates produced by \texttt{B7-GeomIso} which isolates selective ranking; \texttt{A1-ASTCov(Opt)} introduces $\Sigma_{\mathrm{eff},i}$ inside optimization without degeneracy abstention; \texttt{A2-ASTCov(Abstain)} adds geometric and residual status gating (\texttt{VALID} only); and \texttt{A3-ASTCov(Full)} adds within-view and cross-view association barriers. Results obtained with \texttt{A0}, including the 16.84\% AURC reduction, do not transfer automatically to the end-to-end accuracy of \texttt{A3}.

\begin{algorithm}[t]
\caption{AST-Cov Pipeline (\texttt{A3\_ASTCov\_AssocGated})}
\label{alg:ast_cov}
\begin{algorithmic}[1]
\Require Calibrated $(\mathrm{cam}_W, \mathrm{cam}_E)$, detections $(B_i, \vecb{u}_i, c_i, t_i)$, config $\mathcal{C}$ (\texttt{ast\_cov\_p1\_v1.0})
\State Run within-view Hungarian tracking on $W, E$ to assign $\mathrm{tid}_i[k]$ and flag $\mathrm{ambig}_i[k]$ ($d_{\mathrm{ground}} < 0.9\,\mathrm{m}$ or margin $< 0.25$).
\State Match cross-view detections ($W \leftrightarrow E$); flag ambiguity if margin $< 4.0\,\mathrm{px}$ or unmatched.
\State Build \texttt{safe\_interval\_mask} on brackets $[l, l+1]$ requiring $\Delta t_E \le 0.085\,\mathrm{s}$, $\mathrm{tid}_{E,l}=\mathrm{tid}_{E,l+1}>0$, and zero ambiguity.
\State Estimate $\Delta t$ over $[-120, +120]\,\mathrm{ms}$ with motion, flat, and multimodal guards; compute $\sigma_{\Delta t, W}, \sigma_{\Delta t, E}$.
\State Interpolate stream $E$ strictly across safe brackets; compute 2D velocities $\vecb{g}_W, \vecb{g}_E$ ($\le 0.12\,\mathrm{s}$ gap).
\State Construct $\Sigma_{\mathrm{eff},i} = (\sigma_{\mathrm{det}}(c_i)^2 + \sigma_{\mathrm{cal}}^2)\matb{I}_2 + \sigma_{\Delta t,i}^2 \vecb{g}_i\vecb{g}_i^\top$.
\State Initialize $\hat{\vecb{X}}_0$ via undistorted DLT; optimize Eq.~\eqref{eq:huber_obj} ($\le 12$ Huber-LM steps, $\delta_H=2.5$).
\State Compute $\matb{H}$, $s_{\mathrm{res}} = \clip(\chi^2/2, 1, 25)$, $\Sigma_{\mathrm{3D}} = s_{\mathrm{res}}\matb{H}^{-1}$, and $U_{\mathrm{rms}} = \sqrt{\tr(\Sigma_{\mathrm{3D}})}$.
\State Classify \texttt{JointStatus}; abstain if $\theta_{\mathrm{ray}} < 4.5^\circ$, $\kappa_H > 4\times 10^4$, reprojection $> 12\,\mathrm{px}$, or ambiguous.
\State \Return $\hat{\vecb{X}}, U_{\mathrm{rms}}, \Sigma_{\mathrm{3D}}$, \texttt{JointStatus}, \texttt{valid}, \texttt{valid\_abstained}.
\end{algorithmic}
\end{algorithm}

\section{Experimental Protocol and Datasets}

\subsection{Experimental Chronology and Parameter-Freezing Protocol}
To prevent test-set leakage, evaluation followed four stages in chronological order: (1) exploratory prototyping on synthetic development seeds \texttt{100..202}; (2) parameter calibration and lock on split \texttt{DEV\_CAL} (seeds \texttt{1100..1103}), producing frozen configuration \texttt{ast\_cov\_p1\_v1.0} (SHA-256 \texttt{3088f4aa...}); (3) development validation on seeds \texttt{1200..1207} alongside pre-registration of the 18-hypothesis Holm--Bonferroni family and engineering thresholds ($10\%$ AURC reduction, $0.5\,\mathrm{mm}$ anisotropy margin, $[0.85, 0.98]$ empirical coverage band); and (4) a single confirmatory run on held-out evaluation seeds \texttt{2100..2107} and four disjoint real-world windows, with no parameter changes or post-hoc threshold adjustment.

\subsection{Synthetic Benchmark and Dataset Distributions}
Confirmatory synthetic evaluation uses the held-out split of $N=8$ independent seed clusters (\texttt{2100..2107}), disjoint from exploratory (\texttt{100..202}), calibration (\texttt{1100..1103}), and development validation (\texttt{1200..1207}) seeds. Each cluster instantiates 19 stratified regimes (152 trajectories total, $2.5\,\mathrm{s}$ each, $J=8$ joints), summarized in Table~\ref{tab:dataset_summary} alongside all real-world evaluation intervals:
\begin{itemize}
\item \emph{Synchronized references:} Clean noiseless 60/60\,Hz (\texttt{S01}) and 1.5\,px Gaussian 60/60\,Hz (\texttt{S02}).
\item \emph{Primary asynchronous regimes (6 regimes):} Constant 25\,ms offset at 60/60\,Hz (\texttt{S03}), unequal 30/60\,Hz +45\,ms offset (\texttt{S04}), curved accelerated $6.0\,\mathrm{m/s}$ motion with +40\,ms offset and 350\,ppm clock drift (\texttt{S05}), extreme +80\,ms offset (\texttt{S06}), variable-frame-rate $\pm 5$\,ms jitter (\texttt{S07}), and non-i.i.d.\ cross-view correlated pixel noise $\rho=0.75$ (\texttt{S12}).
\item \emph{Unseen chirp trajectories (4 regimes, \texttt{S16}--\texttt{S19}):} Held-out frequency-chirp motion family unseen during development under 30/60\,Hz +45\,ms offset (\texttt{S16}), 350\,ppm drift + VFR jitter (\texttt{S17}), heavy-tailed Student-$t$ ($\mathrm{df}=3$) noise with miscalibrated confidence (\texttt{S18}), and 20\% missing joints + 2.5\,px calibration error (\texttt{S19}).
\item \emph{Stress and degeneracy regimes:} Slow walking (\texttt{S08}), 25\% missing joints (\texttt{S09}), view dropout bursts (\texttt{S10}), 10\% overconfident gross outliers (\texttt{S11}), 3\,px calibration bias (\texttt{S13}), two-person crossing with track swaps (\texttt{S14}), and compound narrow $1.5\,\mathrm{m}$ stereo baseline degeneracy (\texttt{S15}).
\end{itemize}
Statistical inference treats the 8 random seed clusters as the independent experimental units; the 152 trajectories and the thousands of correlated frame-joints are not treated as independent.

\subsection{Reserved Real-World CalTennis Evaluation}
Real-world validation uses four reserved dual-camera intervals extracted from the calibrated collegiate tennis dataset CalTennis (\texttt{demalenk/caltennis}, commit \texttt{4af17dd}, license \texttt{CC-BY-NC-4.0}) using cached DirectML YOLOX-M \cite{ge2021yolox} and RTMPose-M \cite{jiang2023rtmpose} weights without additional downloads:
\begin{enumerate}
\item \texttt{01\_23} (\texttt{01\_23\_2026\_17\_00\_court2}, West frames 3,800--4,099, 63.38--68.36\,s): 60\,Hz controlled far-court singles play; calibration reprojection $(2.05, 2.26)\,\mathrm{px}$.
\item \texttt{02\_18} (\texttt{02\_18\_2026\_16\_30\_court1}, dynamic rally segment, West frames 58,492--59,092, 1,950.10--1,970.10\,s): Fast dynamic rally play; calibration reprojection $(1.55, 1.87)\,\mathrm{px}$.
\item \texttt{02\_26} (\texttt{02\_26\_2026\_16\_30\_court1}, West frames 137,856--138,455, 2,300.01--2,310.01\,s): Multi-person doubles crossing stress; calibration reprojection $(1.12, 2.73)\,\mathrm{px}$.
\item \texttt{09\_18} (\texttt{09\_18\_2025\_16\_15\_court5}, West frames 4,200--4,499, 70.07--75.06\,s): Fisheye camera geometry ($4.26, 1.52\,\mathrm{px}$).
\end{enumerate}

\begin{table*}[t]
\centering
\scriptsize
\setlength{\tabcolsep}{4pt}
\caption{Dataset distribution across held-out synthetic strata (seeds \texttt{2100..2107}) and CalTennis intervals ($J=8$ joints).}
\label{tab:dataset_summary}
\begin{tabular}{lrrrrrr}
\toprule
\textbf{Dataset / Stratum} & \textbf{Regimes / Sess.} & \textbf{Traj.} & \textbf{W Frames} & \textbf{Attempted $(k,j)$} & \textbf{Base Cov.\ (\%)} & \textbf{Gated Cov.\ (\%)} \\
\midrule
Sync (\texttt{S01}--\texttt{S02}) & 2 regimes & 16 & 2,400 & 19,200 & 99.58 (\texttt{A0}) & 99.58 (\texttt{A2}) \\
Primary Async (\texttt{S03}--\texttt{S07,S12}) & 6 regimes & 48 & 4,200 & 33,600 & 99.69 (\texttt{A0}) & 99.69 (\texttt{A2}) \\
Unseen Chirp (\texttt{S16}--\texttt{S19}) & 4 regimes & 32 & 2,400 & 19,200 & 87.87 (\texttt{A0}) & 87.87 (\texttt{A2}) \\
Stress / Degen.\ (\texttt{S08}--\texttt{S11,S13}--\texttt{S15}) & 7 regimes & 56 & 6,600 & 52,800 & 83.22 (\texttt{A0}) & 75.78 (\texttt{A2}) \\
\textbf{Synthetic Total} & \textbf{19 regimes} & \textbf{152} & \textbf{15,600} & \textbf{124,800} & \textbf{90.89 (\texttt{A0})} & \textbf{87.74 (\texttt{A2})} \\
\midrule
\texttt{01\_23} Singles (60\,Hz) & 1 session & -- & 300 & 2,400 & 97.67 (\texttt{B7}) & 97.08 (\texttt{A3}) \\
\texttt{02\_18} Dynamic Rally & 1 session & -- & 601 & 4,808 & 100.00 (\texttt{B7}) & 79.20 (\texttt{A3}) \\
\texttt{02\_26} Doubles Crossing & 1 session & -- & 600 & 4,800 & 98.81 (\texttt{B7}) & 46.85 (\texttt{A3}) \\
\texttt{09\_18} Fisheye Camera & 1 session & -- & 300 & 2,400 & 98.33 (\texttt{B7}) & 70.25 (\texttt{A3}) \\
\textbf{Real CalTennis Total} & \textbf{4 sessions} & \textbf{--} & \textbf{1,801} & \textbf{14,408} & \textbf{98.94 (\texttt{B7})} & \textbf{69.91 (\texttt{A3})} \\
\bottomrule
\end{tabular}
\end{table*}

The real dataset has three limitations: (i) \emph{no independent real-world 3D MoCap ground truth exists}; (ii) \emph{no simultaneous third held-out camera view is available} for triangulation cross-validation; and (iii) while none of these four temporal windows were touched during AST-Cov development (zero development overlap), earlier downstream kinematic studies explored separate portions of \texttt{01\_23}, \texttt{02\_18}, and \texttt{09\_18}. CalTennis results are therefore consistency proxies on collegiate tennis. They do not measure absolute 3D biomechanical accuracy and do not cover professional ATP/WTA play.

\subsection{Baselines and Evaluation Metrics}
Baselines include nearest-frame DLT (\texttt{B0-DLT(Nearest)}), nearest Huber (\texttt{B3}), aligned Huber nonlinear (\texttt{B5-AlignHuber}), existing strict $8.5\,\mathrm{ms}$ greedy 1-to-1 temporal matching with $6\,\mathrm{px}$ reprojection filtering (\texttt{B6a-StrictDP}), spatial geometric isotropic uncertainty (\texttt{B7-GeomIso}), Savitzky--Golay smoothed triangulation (\texttt{B8-SavGol}), and a training-free analytical isotropic confidence-weighted comparator (\texttt{B9-IsoIRLS}), alongside oracle-offset comparators (\texttt{Oracle-ASTCov}). Negative uncertainty controls (\texttt{CTRL-TraceMatchedIso}, \texttt{CTRL-DirShuffled}, \texttt{CTRL-DirRotated90}) share identical \texttt{B7} coordinates.

Synthetic evaluation measures full-coverage MPJPE (mm), matched-coordinate AURC (mm, integrating selective Euclidean error over retained coverage $(0, 1]$), catastrophic error rate ($>200\,\mathrm{mm}$), empirical 95\% Mahalanobis ellipsoid coverage (\texttt{cov95}, target band $[0.85, 0.98]$), cross-view match accuracy, and bridged identity switches. On real CalTennis footage, where true 3D coordinates are unknown, we report end-to-end coverage, per-session bone-length Coefficient of Variation (CV, \%) referenced to frozen development-split median limb lengths disjoint from held-out evaluation intervals (including disjoint held-out limbs: pelvis, right upper arm, right forearm), and \texttt{PROXY\_AURC} (mm) ordering limb-length deviations by joint-pair uncertainty $\sqrt{U_a^2 + U_b^2}$. Anatomical consistency measures the precision and temporal stability of rigid segments; it is \emph{not} a measure of absolute 3D joint localization accuracy.

\section{Results}

\begin{table*}[t]
\centering
\scriptsize
\setlength{\tabcolsep}{2.5pt}
\caption{Confirmatory paired seed-cluster results ($N=8$ clusters, seeds \texttt{2100..2107}): uncertainty ranking (\texttt{H1a}), directionality (\texttt{H1b}), and full-coverage optimization (\texttt{H2}, in mm).}
\label{tab:confirmatory_main}
\begin{tabular}{llrrrrlrr}
\toprule
\textbf{Regime Agg.} & \textbf{Comparison (\texttt{A} vs.\ \texttt{B})} & \textbf{Mean \texttt{A}} & \textbf{Mean \texttt{B}} & \textbf{$\Delta$} & \textbf{Rel.\%} & \textbf{95\% CI} & \textbf{$p_{\mathrm{perm}}$ (1-s.)} & \textbf{$p_{\mathrm{Holm}}$} \\
\midrule
Primary Async (6) & \texttt{A0} vs.\ \texttt{B7-GeomIso} (\texttt{H1a}, AURC) & 31.578 & 37.972 & $-6.394$ & $-16.84$ & $[-10.050, -2.963]$ & 0.00391 & 0.07031 \\
Primary Async (6) & \texttt{A0} vs.\ \texttt{B9-IsoIRLS} (\texttt{H1a}, AURC) & 31.578 & 37.930 & $-6.353$ & $-16.75$ & $[-10.012, -2.917]$ & 0.00391 & 0.07031 \\
All Async (10) & \texttt{A0} vs.\ \texttt{B7-GeomIso} (\texttt{H1a}, AURC) & 28.610 & 33.199 & $-4.589$ & $-13.82$ & $[-6.574, -2.670]$ & 0.00391 & 0.07031 \\
Unseen Chirp (4) & \texttt{A0} vs.\ \texttt{B7-GeomIso} (\texttt{H1a}, AURC) & 24.159 & 26.040 & $-1.881$ & $-7.22$ & $[-2.793, -1.077]$ & 0.00391 & 0.07031 \\
\midrule
Primary Async (6) & \texttt{A0} vs.\ \texttt{CTRL-TraceMatchedIso} (\texttt{H1b}) & 31.578 & 32.859 & $-1.281$ & $-3.90$ & $[-2.232, -0.424]$ & 0.00391 & 0.07031 \\
Primary Async (6) & \texttt{A0} vs.\ \texttt{CTRL-DirShuffled} (\texttt{H1b}) & 31.578 & 34.998 & $-3.421$ & $-9.77$ & $[-5.432, -1.506]$ & 0.00391 & 0.07031 \\
Primary Async (6) & \texttt{A0} vs.\ \texttt{CTRL-DirRotated90} (\texttt{H1b}) & 31.578 & 36.546 & $-4.968$ & $-13.59$ & $[-7.864, -2.176]$ & 0.00391 & 0.07031 \\
All Async (10) & \texttt{A0} vs.\ \texttt{CTRL-TraceMatchedIso} (\texttt{H1b}) & 28.610 & 29.450 & $-0.840$ & $-2.85$ & $[-1.357, -0.361]$ & 0.00391 & 0.07031 \\
Unseen Chirp (4) & \texttt{A0} vs.\ \texttt{CTRL-TraceMatchedIso} (\texttt{H1b}) & 24.159 & 24.336 & $-0.177$ & $-0.73$ & $[-0.466, +0.055]$ & 0.17188 & 0.17188 \\
\midrule
Primary Async (6) & \texttt{A1} vs.\ \texttt{B5-AlignHuber} (\texttt{H2}, MPJPE) & 40.513 & 40.695 & $-0.182$ & $-0.45$ & $[-0.262, -0.096]$ & 0.00781 & 0.07031 \\
\bottomrule
\end{tabular}
\end{table*}

\subsection{Motion-Dependent Selective Uncertainty Ranking (\texttt{H1a})}
\begin{figure*}[t]
\centering
\includegraphics[width=\textwidth]{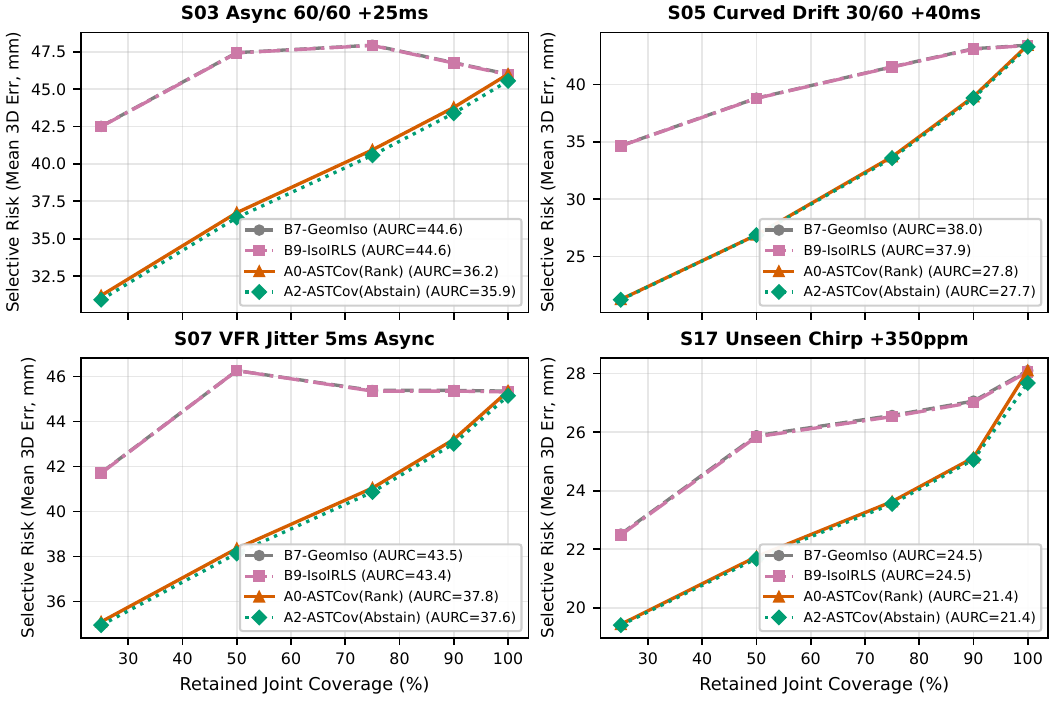}
\caption{Matched-coordinate selective Risk-Coverage profiles across four asynchronous synthetic regimes (\texttt{S03}, \texttt{S05}, \texttt{S07}, \texttt{S17}). \texttt{A0} and \texttt{B7} evaluate identical 3D coordinates ($\max|\Delta \vecb{X}| = 0.0\,\mathrm{mm}$).}
\label{fig:rc_curves}
\end{figure*}

As reported in Table~\ref{tab:confirmatory_main} and Fig.~\ref{fig:rc_curves}, evaluating AST-Cov covariance on coordinates identical to \texttt{B7-GeomIso} (\texttt{max}$|\hat{\vecb{X}}_{\mathrm{A0}} - \hat{\vecb{X}}_{\mathrm{B7}}| = 0.0\,\mathrm{mm}$) improves selective ranking in all $8/8$ reserved seed clusters. On the six primary asynchronous regimes, \texttt{A0} reduces AURC from $37.972\,\mathrm{mm}$ (\texttt{B7}) to $31.578\,\mathrm{mm}$ ($\Delta = -6.394\,\mathrm{mm}$, 16.84\% relative reduction; 95\% bootstrap CI $[-10.050, -2.963]\,\mathrm{mm}$) and outperforms \texttt{B9-IsoIRLS} ($37.930\,\mathrm{mm}$) by 16.75\%. Across all 10 asynchronous regimes combined, AURC drops by 13.82\% ($33.199 \to 28.610\,\mathrm{mm}$). On the four unseen chirp regimes (\texttt{S16}--\texttt{S19}), \texttt{A0} reduces AURC by 7.22\% ($26.040 \to 24.159\,\mathrm{mm}$), a reduction that is positive in all 8 seed clusters but below the pre-registered 10\% engineering threshold. On the synchronized regimes, \texttt{A0} is non-inferior within $0.5\,\mathrm{mm}$ ($0.00\,\mathrm{mm}$ on \texttt{S01}; $21.49$ vs.\ $22.08\,\mathrm{mm}$ on \texttt{S02}).

\subsection{Directionality Ablation and Unseen-Motion Boundary (\texttt{H1b})}
\begin{figure*}[t]
\centering
\includegraphics[width=\textwidth]{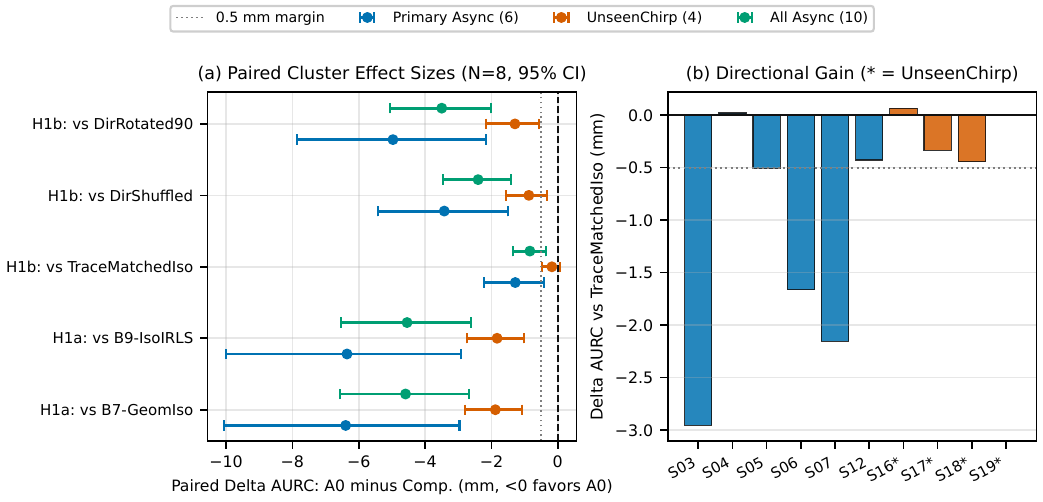}
\caption{Paired cluster AURC differences ($N=8$ seeds) isolating temporal magnitude (\texttt{H1a}) vs.\ anisotropic orientation (\texttt{H1b}), with per-regime deltas vs.\ \texttt{CTRL-TraceMatchedIso}; the UnseenChirp boundary is marked (\texttt{*}).}
\label{fig:dir_ablation}
\end{figure*}

Table~\ref{tab:confirmatory_main} and Fig.~\ref{fig:dir_ablation} isolate the contribution of the directional outer product $\vecb{g}_i\vecb{g}_i^\top$ beyond scalar temporal uncertainty magnitude. On primary asynchronous regimes, \texttt{A0} outperforms \texttt{CTRL-TraceMatchedIso} by $-1.281\,\mathrm{mm}$ (3.90\%, 95\% CI $[-2.232, -0.424]\,\mathrm{mm}$, unadjusted $p=0.00391$), \texttt{CTRL-DirShuffled} by $-3.421\,\mathrm{mm}$ (9.77\%), and \texttt{CTRL-DirRotated90} by $-4.968\,\mathrm{mm}$ (13.59\%). Across all 10 asynchronous regimes, the directional edge narrows to $-0.840\,\mathrm{mm}$ (2.85\%). On the \texttt{UnseenChirp} regimes, directional anisotropy yields only $-0.177\,\mathrm{mm}$ (0.73\%, 95\% CI $[-0.466, +0.055]\,\mathrm{mm}$, unadjusted $p=0.17188$), with individual regimes such as \texttt{S16} ($+0.066\,\mathrm{mm}$) and \texttt{S19} ($+0.005\,\mathrm{mm}$) showing essentially no directional advantage over trace-matched isotropic variance. Whether directional uncertainty beats isotropic temporal uncertainty therefore depends on the regime.

\subsection{Full-Coverage Accuracy (\texttt{H2}) and Ellipsoid Calibration}
\begin{figure*}[t]
\centering
\includegraphics[width=\textwidth]{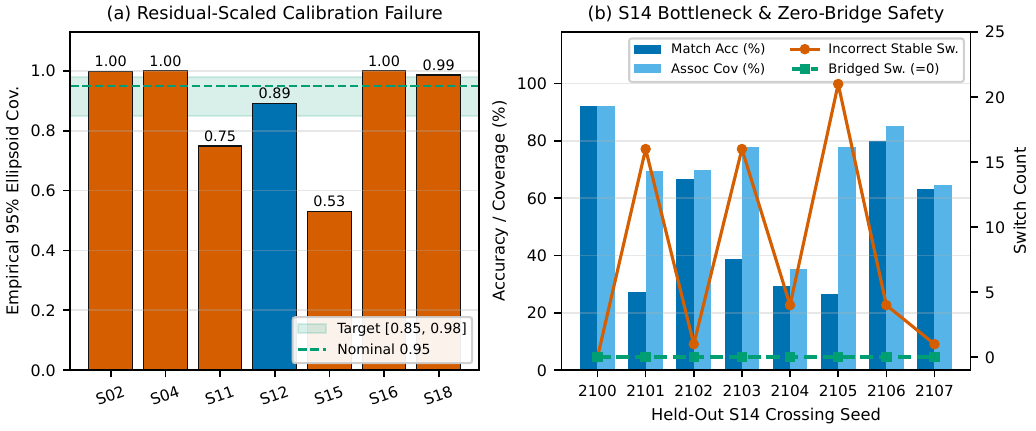}
\caption{Confirmatory failure diagnostics: (a) empirical 95\% ellipsoid coverage violates $[0.85, 0.98]$ across outliers/narrow geometry and over-covers clean streams; (b) \texttt{S14} crossing match accuracy drops to 26.7\%--29.3\% on adversarial seeds despite zero bridged identity switches.}
\label{fig:failures}
\end{figure*}

Integrating AST-Cov covariance weights directly inside Huber triangulation optimization (\texttt{A1}) changes full-coverage MPJPE on primary asynchronous regimes from $40.695\,\mathrm{mm}$ (\texttt{B5-AlignHuber}) to $40.513\,\mathrm{mm}$, a negligible difference of $-0.182\,\mathrm{mm}$ ($0.45\%$). Temporal alignment (\texttt{B5} vs.\ \texttt{B0}, e.g., $43.43$ vs.\ $238.64\,\mathrm{mm}$ on \texttt{S05}) accounts for practically all full-coverage accuracy gains, and \texttt{H2} is not supported. Across seven calibration evaluation regimes (Table~\ref{tab:calib_summary}, Fig.~\ref{fig:failures}a), \texttt{COV\_ResidualScaled} exhibits empirical 95\% ellipsoid coverage ranging from 53.06\% on \texttt{S15} (narrow degenerate compound) and 74.89\% on \texttt{S11} (10\% overconfident outliers) to 99.84\%--100.00\% on \texttt{S02}, \texttt{S04}, and \texttt{S16}, outside the predefined $[0.85, 0.98]$ band.

\begin{table}[t]
\centering
\scriptsize
\setlength{\tabcolsep}{3pt}
\caption{Empirical calibration of \texttt{COV\_ResidualScaled} vs.\ Fixed Fisher (\texttt{target cov95} $\in [0.85, 0.98]$).}
\label{tab:calib_summary}
\begin{tabular}{lcccc}
\toprule
\textbf{Regime} & \textbf{Est.} & \textbf{$\bar{\chi}^2_{\mathrm{mah}}$} & \textbf{cov95} & \textbf{AURC (mm)} \\
\midrule
\texttt{S02} Sync 1.5px & ResScaled & 1.37 & 0.9984 & 21.49 \\
\texttt{S04} Async 30/60 & ResScaled & 1.04 & 1.0000 & 18.31 \\
\texttt{S11} Outlier 10\% & FixedFisher & 33.19 & 0.6968 & 56.17 \\
\texttt{S11} Outlier 10\% & ResScaled & 12.25 & 0.7489 & 47.99 \\
\texttt{S12} CorrNoise & ResScaled & 3.35 & 0.8913 & 38.69 \\
\texttt{S15} NarrowComp & ResScaled & 17.35 & 0.5306 & 1787.16 \\
\texttt{S16} UnseenChirp & ResScaled & 1.01 & 1.0000 & 18.22 \\
\texttt{S18} Student-$t$ & ResScaled & 1.47 & 0.9863 & 25.69 \\
\bottomrule
\end{tabular}
\end{table}

\subsection{Statistical Interpretation Under Small-Cluster Inference}
With $N=8$ independent seed clusters in the frozen confirmatory design, the exact paired sign-flip distribution has $2^8 = 256$ permutations, so the minimum attainable one-sided $p$-value is $1/256 = 0.00391$ (two-sided $0.00781$). Under the pre-registered 18-hypothesis Holm--Bonferroni correction family \cite{holm1979simple}, multiplying by $18$ gives a family minimum adjusted $p_{\mathrm{Holm}} = 0.07031$ (exact $18/256$). The unadjusted permutation result ($p=0.00391$) and the effect sizes ($-16.84\%$ Primary, $-13.82\%$ All Async) meet the pre-registered 10\% engineering criterion in all 8 clusters, but multiplicity-corrected significance at $\alpha = 0.05$ is \emph{not} established. The confidence intervals in Table~\ref{tab:confirmatory_main} are unadjusted cluster intervals.

\subsection{Real-World CalTennis Results and Secondary Matched-Mask Analysis}

\begin{table*}[t]
\centering
\footnotesize
\setlength{\tabcolsep}{2.5pt}
\caption{Reserved real-world CalTennis evaluation (zero 3D GT: anatomical consistency \texttt{PROXY\_AURC} only, in \%, mm) and secondary post-confirmatory matched-\texttt{A3}-mask comparison.}
\label{tab:real_results}
\begin{tabular}{llrrrrrr}
\toprule
\textbf{Interval} & \textbf{Method} & \textbf{Cov.\ (\%)} & \textbf{E2E CV\%} & \textbf{Proxy AURC} & \textbf{Held-Out AURC} & \textbf{Mat.-\texttt{A3} CV\%} & \textbf{Mat.-\texttt{A3} AURC} \\
\midrule
\multirow{4}{*}{\texttt{01\_23} Singles}
 & \texttt{B6a-StrictDP} & 97.71 & 5.63 & 10.72 & 7.77 & -- & -- \\
 & \texttt{B7-GeomIso} & 97.67 & 5.55 & 10.78 & 8.31 & 5.24 & 10.78 \\
 & \texttt{A0-ASTCov(Rank)} & 97.67 & 5.55 & 10.77 & 8.09 & 5.24 & 10.76 \\
 & \texttt{A3-ASTCov(Full)} & 97.08 & 5.08 & 10.60 & 7.84 & 5.08 & 10.61 \\
\midrule
\multirow{5}{*}{\texttt{02\_18} Rally}
 & \texttt{B6a-StrictDP} & 70.32 & 11.71 & 30.17 & 29.28 & -- & -- \\
 & \texttt{B7-GeomIso} & 100.00 & 18.94 & 32.87 & 32.57 & 14.40 & 30.13 \\
 & \texttt{A0-ASTCov(Rank)} & 100.00 & 18.94 & 32.81 & 32.49 & 14.40 & 30.09 \\
 & \texttt{A1-ASTCov(Opt)} & 100.00 & 22.15 & 32.24 & 31.51 & 14.29 & 29.59 \\
 & \texttt{A3-ASTCov(Full)} & 79.20 & 14.29 & 29.65 & 28.91 & 14.29 & 29.60 \\
\midrule
\multirow{5}{*}{\texttt{02\_26} Doubles}
 & \texttt{B6a-StrictDP} & 42.02 & 7.29 & 23.28 & 21.78 & -- & -- \\
 & \texttt{B7-GeomIso} & 98.81 & 37.03 & 47.43 & 41.49 & 22.78 & 24.26 \\
 & \texttt{A0-ASTCov(Rank)} & 98.81 & 37.03 & 48.01 & 42.21 & 22.78 & 24.36 \\
 & \texttt{A1-ASTCov(Opt)} & 98.81 & \textbf{107.64} & 60.29 & 56.51 & 40.83 & 24.52 \\
 & \texttt{A3-ASTCov(Full)} & 46.85 & 7.81 & 23.29 & 22.00 & 7.81 & 23.43 \\
\midrule
\multirow{4}{*}{\texttt{09\_18} Fisheye}
 & \texttt{B6a-StrictDP} & 64.08 & 19.08 & 40.49 & 28.15 & -- & -- \\
 & \texttt{B7-GeomIso} & 98.33 & 25.31 & 42.97 & 33.17 & 17.52 & 39.58 \\
 & \texttt{A0-ASTCov(Rank)} & 98.33 & 25.31 & 43.00 & 33.07 & 17.52 & 39.61 \\
 & \texttt{A3-ASTCov(Full)} & 70.25 & 20.10 & 40.63 & 28.40 & 20.10 & 40.60 \\
\bottomrule
\end{tabular}
\end{table*}

\begin{figure*}[t]
\centering
\includegraphics[width=\textwidth]{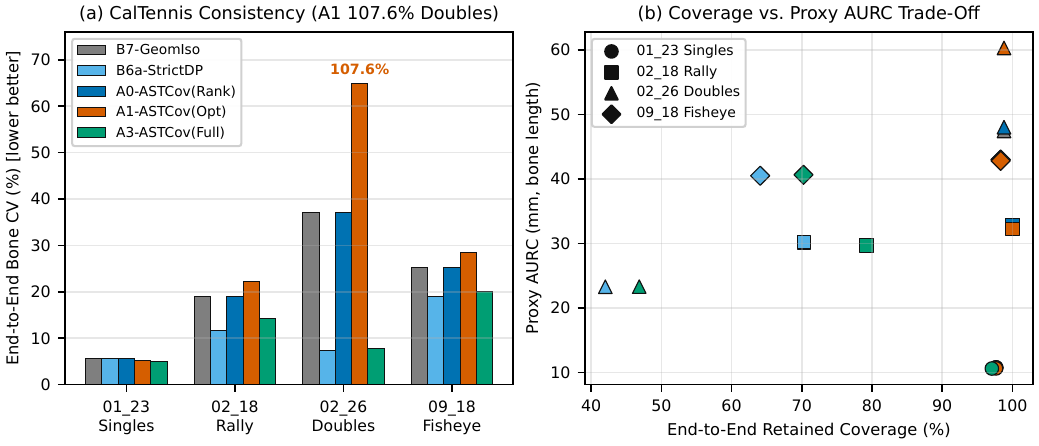}
\caption{CalTennis proxy evaluation across all four reserved intervals: (a) end-to-end bone CV, where un-gated \texttt{A1} reaches 107.64\% on doubles and \texttt{A3} reduces it to 7.81\%; (b) retained coverage versus \texttt{PROXY\_AURC} Pareto trade-offs.}
\label{fig:real_proxy}
\end{figure*}

Table~\ref{tab:real_results} and Fig.~\ref{fig:real_proxy} summarize all four reserved CalTennis intervals. On controlled 60\,Hz singles (\texttt{01\_23}), all aligned methods keep $>97\%$ coverage (\texttt{A3} 97.08\%, \texttt{B6a} 97.71\%) with near-identical \texttt{PROXY\_AURC} (\texttt{A0} $10.77\,\mathrm{mm}$ vs.\ trace-matched isotropic $10.75\,\mathrm{mm}$). On dynamic rally footage (\texttt{02\_18}), \texttt{A3} retains more joints than strict matching \texttt{B6a} (79.20\% vs.\ 70.32\% coverage) with lower \texttt{PROXY\_AURC} ($29.65$ vs.\ $30.17\,\mathrm{mm}$) but higher e2e bone CV (14.29\% vs.\ 11.71\%). On fisheye \texttt{09\_18}, \texttt{A3} retains 70.25\% vs.\ 64.08\% coverage (\texttt{B6a}) at 20.10\% vs.\ 19.08\% CV.

On multi-person doubles stress (\texttt{02\_26}), interpolation without association gating mixes observations from different athletes. \texttt{B7} reaches 37.03\% bone CV and covariance-weighted \texttt{A1} reaches 107.64\% CV, whereas \texttt{A3} reduces bone CV to 7.81\% at 46.85\% coverage (comparable to \texttt{B6a}'s 7.29\% at 42.02\% coverage). A \emph{secondary, post-confirmatory} analysis restricts the frozen outputs to \texttt{A3}'s exact retained mask (\texttt{Mat.-A3} columns in Table~\ref{tab:real_results}; \texttt{B6a} arrays were not cached in raw snapshots) On these identical joints of \texttt{02\_26}, un-gated \texttt{B7} (22.78\% CV) and \texttt{A1} (40.83\% CV) still contain corrupted interpolated frames that \texttt{A3}'s barrier removes (7.81\% CV). Conversely, on \texttt{09\_18} (\texttt{Mat.-A3}), \texttt{B7} has 17.52\% CV against 20.10\% for \texttt{A3}, so the effect of temporal gating under fisheye distortion is mixed. Neither anatomical consistency nor higher coverage proves real-world 3D accuracy.

\subsection{Association Behavior and Failure Analysis}
Across the 8 reserved \texttt{S14} crossing seeds (Fig.~\ref{fig:failures}b), track-continuity gating yields zero bridged identity switches (0/8 seeds) across detected ambiguities. Frame-level cross-view association accuracy, however, averages only 53.0\% (dropping to 26.7\%--29.3\% on adversarial crossing seeds with up to 21 incorrect but temporally stable associations). Having no bridged switches prevents non-physical interpolation spikes across detected swaps, but it does \emph{not} make multi-person identity tracking reliable. The Supplementary Material documents representative failure modes across the benchmark suite: large timing gaps (\texttt{S06}, plus unconstrained \texttt{01\_23} epipolar sweep settling at $-120\,\mathrm{ms}$), high acceleration (\texttt{S05}), unseen chirp modulation (\texttt{S16}--\texttt{S19}), cross-view correlated noise (\texttt{S12}), overconfident outliers (\texttt{S11}), narrow geometry (\texttt{S15}), 3\,px calibration bias (\texttt{S13}), and coverage reductions (\texttt{S09}, \texttt{02\_26}).

\subsection{Computational Overhead and Latency}

\begin{table}[t]
\centering
\scriptsize
\setlength{\tabcolsep}{2.5pt}
\caption{Measured runtime and memory profile (reconciled benchmarks).}
\label{tab:compute}
\begin{tabular}{lrrrr}
\toprule
\textbf{Stage / Method} & \textbf{ms/fr} & \textbf{ms/jnt} & \textbf{Py MB} & \textbf{Lookah.} \\
\midrule
\texttt{B5-AlignHuber} (CPU) & 1.776 & 0.2220 & 2.028 & 35.0\,ms \\
\texttt{B7-GeomIso} (CPU) & 1.663 & 0.2079 & 2.028 & 35.0\,ms \\
\texttt{A0-ASTCov(Rank)} (CPU) & 1.860 & 0.2325 & 2.028 & 35.0\,ms \\
\texttt{A1-ASTCov(Opt)} (CPU) & 1.276 & 0.1595 & 2.089 & 35.0\,ms \\
\texttt{A3-ASTCov(Full)} (CPU) & 1.266 & 0.1582 & 2.090 & 35.0\,ms \\
Offset Sweep (window) & 0.976 & 0.1220 & -- & Window \\
\texttt{YOLOX+RTM} (DML) & 44.9--72.0 & 5.6--9.0 & -- & 0.0\,ms \\
\bottomrule
\end{tabular}
\end{table}

As summarized in Table~\ref{tab:compute}, pure-NumPy CPU triangulation and AST-Cov propagation (\texttt{Python 3.12.10}, \texttt{NumPy 2.5.4}, Windows AMD64, 5 repeats over 120 frames / 960 joints) run in 1.27--1.86\,ms/frame with $\sim$2.03--2.09\,MB peak traced Python memory. (The gap between \texttt{A3} at 1.266\,ms/frame and \texttt{A0} at 1.860\,ms/frame comes from different eligible joint counts and LM convergence counts; \texttt{A3} is not algorithmically cheaper.) Upstream DirectML 2D YOLOX+RTMPose inference on the four CalTennis intervals takes 44.9--72.0\,ms/frame, so the combined end-to-end time with CPU reconstruction is 46.2--73.9\,ms/frame. Centered bracket interpolation adds about 35\,ms of algorithmic lookahead, and the offset sweep runs once per window. AST-Cov therefore suits offline or buffered near-real-time use and cannot run as zero-latency causal inference.

\section{Discussion}

\subsection{Why Selective Ranking Succeeds While Full-Coverage Optimization Does Not}
AST-Cov improves selective risk ranking (\texttt{H1a}) without improving full-coverage 3D accuracy (\texttt{H2}). When temporal misalignment shifts a projected observation along its velocity vector by $\vecb{g}_i \delta t_{i,k}$, the bias is systematic at that instant. With only two cameras ($4$ pixel constraints for $3$ unknowns), down-weighting the velocity-aligned axis in a single frame cannot recover the missing timing displacement from static geometry unless multi-frame spline priors are added \cite{vo2020spatiotemporal}. Propagating $\sigma_{\Delta t,i}^2 \vecb{g}_i\vecb{g}_i^\top$ through $\matb{H}^{-1}$ does, however, \emph{identify} which joints and timestamps carry inflated velocity-coupled uncertainty, so selective abstention can remove the worst errors first.

\subsection{Temporal Magnitude Versus Directional Anisotropy}
Comparing \texttt{A0} with \texttt{CTRL-TraceMatchedIso} shows that the scalar temporal variance magnitude $\sigma_{\Delta t,i}^2 \|\vecb{g}_i\|_2^2$ accounts for most of the ranking gain ($37.972 \to 32.859\,\mathrm{mm}$). Rank-one directionality ($\vecb{g}_i\vecb{g}_i^\top$) adds a smaller refinement ($32.859 \to 31.578\,\mathrm{mm}$) when epipolar geometry separates errors orthogonal to the viewing rays from errors along them, as on persistent curved trajectories (\texttt{S05}). When trajectories reverse rapidly (\texttt{UnseenChirp}) or the streams are already nearly synchronized at 60\,Hz (\texttt{01\_23}), finite-difference velocity windows blur the direction, and the simpler trace-matched isotropic model or strict geometric matching does about as well.

\subsection{Necessity of Association-Ambiguity Barriers}
Covariance-weighted optimization (\texttt{A1}) fails badly under identity crossings (\texttt{02\_26}: 107.64\% bone CV). Motion-dependent covariance weighting should therefore not be deployed without upstream association-ambiguity barriers (\texttt{A3}).

\section{Limitations and Future Work}

\subsection{Coordinate Calibration, 3D Ground Truth, and Multi-View Constraints}
CalTennis provides no optical MoCap reference; real metrics evaluate anatomical bone consistency and \texttt{PROXY\_AURC} rather than true Euclidean 3D accuracy. No simultaneous third held-out camera view was available for leave-one-out geometric validation on existing two-view recordings, and earlier downstream kinematic studies explored disjoint segments of three source recordings (\texttt{01\_23}, \texttt{02\_18}, \texttt{09\_18}), though AST-Cov parameters were never tuned on the four held-out evaluation windows. We analyzed only four short real intervals and did not extend the evaluation across multiple matches.

\subsection{Statistical Power and Multiplicity Boundaries}
Although we evaluated 152 synthetic episodes, inference over $N=8$ independent seed clusters limits permutation granularity to $1/256 = 0.00391$. Under the frozen 18-hypothesis Holm--Bonferroni family, $p_{\mathrm{Holm}} \ge 0.07031$ throughout, so multiplicity-corrected significance at $\alpha=0.05$ is not claimed.

\subsection{Regime-Dependent Directionality and Approximation Limits}
Directional anisotropy gains (\texttt{H1b}) diminish to 0.73\% ($p=0.17188$) on \texttt{UnseenChirp} and vanish on 60\,Hz real intervals, while covariance-aware LM triangulation (\texttt{A1}) matches aligned Huber triangulation (\texttt{B5}) within $0.182\,\mathrm{mm}$ (\texttt{H2} null). Neglected $\mathcal{O}(\ddot{\vecb{u}}_i\,\delta t^2)$ terms degrade variance under extreme reversals, cross-camera correlations are omitted (\texttt{S12}), linear $\sigma_{\mathrm{det}}(c)$ scaling is uncalibrated against heavy-tailed false positives (\texttt{S11}), synthetic clutter gaps remain, and $\sim$35\,ms centered lookahead precludes zero-latency online execution.

\subsection{Uncalibrated Ellipsoids and Multi-Person Crossing Limits}
Empirical \texttt{cov95} spans 53.06\%--100.00\%, requiring post-hoc calibration before probabilistic interval guarantees can be claimed. In multi-person crossings, frame-level \texttt{S14} crossing accuracy averages 53.0\% because the tracker has no appearance ReID embeddings, and the safety gating reduces retained coverage to 46.85\% on \texttt{02\_26}.

\subsection{Future Research Directions}
Future work should address three gaps: (1) externally synchronized 3+ view or MoCap benchmarks for absolute real-world 3D validation; (2) split-conformal quantile calibration to bring nominal confidence ellipsoids inside target coverage bands; and (3) appearance-aided multi-hypothesis tracking to raise multi-person matching recall while keeping bridged identity switches at zero.

\section{Conclusion}

We presented AST-Cov, an analytical, training-free framework for selective 3D human pose reliability with asynchronous two-view cameras, together with a controlled experimental study of it. With coordinates matched on reserved synthetic regimes, propagating motion-dependent temporal uncertainty improves risk-coverage ranking (16.84\% primary asynchronous AURC reduction, 13.82\% overall, unadjusted $p=0.00391$, $p_{\mathrm{Holm}}=0.07031$). Temporal magnitude explains most of this gain, and the contribution of directional anisotropy depends on the regime. Full-coverage triangulation accuracy does not improve beyond temporal alignment (0.45\%), raw 95\% confidence ellipsoids are uncalibrated (53.06\%--100.00\%), and multi-person footage needs association-aware interpolation barriers to prevent blowups at identity crossings.

\section{Ethics, Licensing, and Code Availability}

\subsection{Ethics, Licensing, Privacy, and AI-Assisted Technologies}
This study conducts secondary analysis exclusively on previously published, openly licensed collegiate tennis recordings and deterministic synthetic trajectories, with zero new human-subject recruitment, clinical intervention, or biometric identification/re-identification of individuals; no identifiable facial close-ups or personal metadata beyond original public video links are published. We used Claude while doing the research and writing the manuscript. It helped us brainstorm and refine ideas, think through methods, tighten technical explanations, and clean up the language. We checked everything it gave us and rewrote it where needed. The methodology, experimental design, implementation, results, and interpretations are ours, and so is responsibility for the final manuscript. We did not use AI to produce any of the experimental results reported here.

\subsection{Data and Code Availability}
Real-world tennis footage originates from the publicly hosted CalTennis dataset (\texttt{demalenk/caltennis}, repository commit \texttt{4af17dd4d398aad4116a35b5a74de4388658d356}) under the Creative Commons Attribution-NonCommercial 4.0 (\texttt{CC-BY-NC-4.0}) license, and local cached 2D pose weights derive from public YOLOX-M \cite{ge2021yolox} and RTMPose-M \cite{jiang2023rtmpose} checkpoints; third-party videos and binary model weights are not redistributed. The complete analytical reconstruction source code, deterministic synthetic generator, frozen configuration (\texttt{ast\_cov\_p1\_v1.0}, SHA-256 \texttt{3088f4aa...}), and verification scripts are publicly accessible at \url{https://github.com/jiggsnoway/Motion-Dependent-Uncertainty-for-Asynchronous-Stereo-Human-Pose-Reconstruction}.

\bibliographystyle{IEEEtran}
\bibliography{references}

\end{document}